\documentclass[conference]{IEEEtran}
\usepackage{times}

\usepackage[numbers]{natbib}
\usepackage{multicol}
\usepackage[bookmarks=true]{hyperref}
\hypersetup{hidelinks}
\usepackage{graphicx}
\usepackage{booktabs}
\usepackage{amsmath,amssymb}
\usepackage{xcolor}
\usepackage{stfloats} 

\usepackage{tikz}
\usetikzlibrary{positioning,arrows.meta,fit,calc,backgrounds,decorations.pathreplacing,shapes.geometric,plotmarks}

\definecolor{bpOurs}{RGB}{0,114,178}      
\definecolor{bpPrior}{RGB}{213,94,0}      
\definecolor{bpData}{RGB}{0,158,115}      
\definecolor{bpAccent}{RGB}{230,159,0}    
\definecolor{bpGray}{RGB}{110,110,110}    
\definecolor{bpLight}{RGB}{238,238,238}   
\colorlet{bpOursFill}{bpOurs!18}
\colorlet{bpPriorFill}{bpPrior!15}
\colorlet{bpDataFill}{bpData!15}

\tikzset{
  bp/base/.style   ={draw=black!70, line width=0.5pt, rounded corners=2pt, align=center,
                     font=\sffamily\scriptsize, minimum height=0.6cm, inner sep=3pt},
  bp/module/.style ={bp/base, fill=white},
  bp/frozen/.style ={bp/base, fill=bpLight, draw=bpGray, text=black!80},
  bp/ours/.style   ={bp/base, fill=bpOursFill, draw=bpOurs, line width=0.7pt},
  bp/prior/.style  ={bp/base, fill=bpPriorFill, draw=bpPrior},
  bp/data/.style   ={bp/base, fill=bpDataFill, draw=bpData},
  bp/todo/.style   ={bp/base, dashed, draw=bpGray, text=bpGray},
  bp/flow/.style   ={-{Latex[length=1.6mm]}, line width=0.6pt, black!75},
  bp/note/.style   ={font=\sffamily\tiny, text=bpGray, align=center},
  bp/panel/.style  ={font=\sffamily\footnotesize\bfseries, anchor=west},
  bp/frame/.style  ={draw=black!70, fill=white, line width=0.4pt},
}

\newif\ifsubmission
\submissionfalse
\ifdefined\SUBMISSION\submissiontrue\fi 

\begin{document}

\title{MIKU: Training-Free Adaptation of Vision-Language-Action Models via Retrieval-Augmented Flow Steering}

\ifsubmission
\author{Author Names Omitted for Anonymous Review. Paper-ID 318}
\else
\author{\IEEEauthorblockN{Kaneyoshi Hiratsuka}
\IEEEauthorblockA{Kyoto University}
\and
\IEEEauthorblockN{Satoshi Yamamori}
\IEEEauthorblockA{Kyoto University}
\and
\IEEEauthorblockN{Jun Morimoto}
\IEEEauthorblockA{Kyoto University}}
\fi

\maketitle

\begin{abstract}
Vision-language-action (VLA) policies still fail under modest scene changes, yet a human who watches can often correct them on the spot; in flow-matching VLAs, the operator does so by writing a coarse direction into the sampling noise, without changing any weight.
Such a correction acts only at the moment it is given, and keeping it requires fine-tuning, which delays every correction by a training run.
We hypothesize that a human correction remains valid at states similar to the one where it was given, so that a robot can keep corrections as data rather than as weights and use each one from the moment it is given.
Following this hypothesis, we present MIKU (Memorizing Interventions for Knowledge Utilization), a training-free method that stores each intervention as a pair of a latent key from the policy's own backbone and the operator's direction.
Whenever the nearest stored key lies within the largest nearest-neighbor distance among the stored keys, MIKU writes that key's direction into the noise again.
On six perturbed LIBERO-plus manipulation tasks, a single corrected episode raises the mean success rate on new initial states from 24\% to 68\% without a gradient step, matching fine-tuning with 5,000 steps on the same episode and fine-tuning with early stopping on five times as many episodes.
\end{abstract}

\IEEEpeerreviewmaketitle

\input{fig/fig1_overview}
\section{Introduction}
\label{sec:intro}

Vision-language-action (VLA) models trained on large robot datasets follow language instructions across many manipulation tasks~\cite{brohan2023rt2,kim2024openvla,black2024pi0,intelligence2025pi05}, yet modest scene changes, such as a moved camera, a different initial robot pose or a paraphrased instruction, still break them~\cite{fei2025liberoplus,zhou2025liberopro,wang2024vlatest,pumacay2024colosseum}.
A human who watches such a failure can often repair it on the spot.
Flow-matching VLAs integrate a deterministic flow from sampling noise to an action chunk~\cite{lipman2022flow,black2024pi0}: Flow Control writes a keyboard direction into this noise, which yields actions that follow the operator while staying close to the policy's own~\cite{kao2026flowcontrol}, and Flow Reversal Steering inverts a coarse action into the noise that produces it~\cite{tang2026frs}.

Such a correction acts only at the step where the operator gives it, so keeping it currently means learning from it, by fine-tuning the policy on the corrected episodes or by training an additional latent policy on them~\cite{kelly2019hgdagger,kao2026flowcontrol,murray2026flowdagger}.
Until that training run ends, the robot repeats the failure that the operator has just corrected, and the run itself sees only the few trajectories of the corrected episodes.

An operator, however, corrects in response to what the robot faces, and the same direction suits every state that presents the same problem.
Our research hypothesis is that a human correction remains valid at states similar to the one where it was given.
This hypothesis is bolder than it sounds.
For a few corrections to be reusable at all, a VLA under a perturbation must fail not at arbitrary states but in a few situations that recur across initial states, each repairable by a single direction.
The corrections of a single episode would then improve the policy on initial states the operator never saw.
A correction could also be kept as data rather than as weights: stored with the state where it was given and replayed whenever a similar state recurs, it is usable from the moment it is given.
Learning from corrections would thus follow the division that complementary learning systems theory proposes for the brain, in which a fast memory keeps single experiences and slower learning later consolidates them into lasting knowledge~\cite{mcclelland1995cls}.
A memory of corrections supplies the fast half, and fine-tuning becomes a later consolidation instead of a precondition for using a correction.

MIKU (Memorizing Interventions for Knowledge Utilization) is the method that follows from this hypothesis for flow-matching VLAs (Fig.~\ref{fig:overview}).
It stores each intervention given through Flow Control as a pair of a latent key of the state at that moment and the operator's direction.
At every replanning step of a later episode, it writes the direction of the nearest stored key into the noise again when that key lies within a recall radius set by the spacing of the stored keys.
The key is read from the hidden states of the policy's own vision-language backbone, which encode symbolic task states~\cite{lu2025probing} and are computed for every action anyway, so the memory needs no model besides the policy.
No gradient step is taken and no rollout beyond the corrected episodes is needed, and because an episode without any recall is exactly the episode of the frozen policy, every change in outcome can be attributed to a recall.

Closest to MIKU, Retrieve-then-Steer also retrieves from a memory to steer a flow sampler~\cite{zhao2026rts}, and Dejavu retrieves successful experience to condition a learned residual correction~\cite{wu2026dejavu}.
Both memories hold the robot's own successful executions, and Retrieve-then-Steer starts the flow from a retrieved action chunk, which needs nearly the same scene in memory.
MIKU instead memorizes human interventions recorded where the policy fails and replays only a translation direction, which leaves the rest of the motion to the policy's response to the current observation.

Two auxiliary hypotheses separate this account from simpler explanations of a gain: (i) the gain depends on which direction is recalled, not only on when the memory acts, and (ii) fine-tuning, which changes the policy everywhere, outperforms MIKU only on states where the memory never recalls.
Our contributions are the research hypothesis and MIKU, the training-free memory that tests it.
On six perturbed LIBERO-plus tasks, the gain of MIKU comes from the recalled directions, not from writing into the noise as such, and MIKU outperforms Retrieve-then-Steer with the same corrected episodes on all six tasks.
A single corrected episode raises the mean success rate on held-out initial states from 24\% to 68\% without a gradient step, as high as fine-tuning with 5,000 steps on the same episode.

\section{Related Work}
\label{sec:related}

\textbf{Steering generative policies at inference time.}
Diffusion and flow-matching policies can be changed without retraining by biasing the sampler toward user sketches~\cite{wang2024itps}, by acting in the noise space with a policy trained by reinforcement learning~\cite{wagenmaker2025dsrl}, or by writing a human input into the noise~\cite{kao2026flowcontrol,tang2026frs}; language corrections steer hierarchical policies through intermediate motion commands~\cite{belkhale2024rth,shi2024yay}.
These methods act on the current step; MIKU uses Flow Control as its write operation and adds the memory that carries a correction to later episodes.

\textbf{Memory and retrieval for robot policies.}
Retrieval has served imitation by predicting actions from nearest neighbors in a learned representation~\cite{pari2021vinn} and by selecting prior data for training~\cite{memmel2024strap}.
Retrieve-then-Steer starts the flow sampler of a frozen VLA from an aggregate of action chunks retrieved from the robot's own successful rollouts~\cite{zhao2026rts}, and Dejavu adds to a retrieved successful step a residual action predicted by a network trained with reinforcement learning~\cite{wu2026dejavu}; Sec.~\ref{sec:intro} contrasts both with MIKU.

\textbf{Learning from human interventions.}
Interactive imitation learning aggregates expert corrections into the training set~\cite{ross2011dagger,kelly2019hgdagger}, and deployment-time variants weight intervention data~\cite{liu2022sirius} or use interventions for reinforcement learning~\cite{luo2023rlif,luo2024hilserl}.
For flow policies, Flow Control fine-tunes the VLA on steered episodes~\cite{kao2026flowcontrol}, and FlowDAgger trains a latent policy on human actions inverted into noise~\cite{murray2026flowdagger}.
All of these update parameters; we use low-rank fine-tuning~\cite{hu2021lora} on the same interventions as the baseline and as the consolidation step after MIKU.

\section{MIKU}
\label{sec:method}

If a correction stays valid near the state where it was given, it suffices to store it with a key of that state and to replay it when a nearby key recurs. MIKU does this: it adds a memory to a frozen flow-matching VLA and changes nothing else (Fig.~\ref{fig:overview}b).
It records interventions with Flow Control (Sec.~\ref{sec:fc}, \ref{sec:record}), recalls them by comparing latent keys at every replan (Sec.~\ref{sec:recall}), and leaves fine-tuning on the same interventions for later (Sec.~\ref{sec:consolidate}).

\subsection{Problem setting}
\label{sec:problem}
A flow-matching VLA $\pi_\theta$ with weights $\theta$ is deployed on a task on which it often fails.
An operator corrects $n$ episodes: at replans of their choice they give the direction $\mathbf{u}\in\mathbb{S}^2$ in which the gripper should move, and at all other replans the policy acts alone.
From these episodes alone, without updating $\theta$ and without further rollouts of the task, we aim to raise the success rate of $\pi_\theta$ from new initial states.

\subsection{Preliminaries: flow sampling and Flow Control}
\label{sec:fc}
At replanning step $t$ (replan for short), the VLA encodes the camera images and proprioception $o_t$ and the instruction $\ell$ with its vision-language model (VLM) backbone, in which a SigLIP image encoder feeds a language model~\cite{intelligence2025pi05}, and its action expert integrates a learned velocity field from a noise sample $\boldsymbol{\epsilon}_t$ to an action chunk $\mathbf{A}_t$,
\begin{equation}
\mathbf{A}_t=\Phi_\theta(\boldsymbol{\epsilon}_t;\,o_t,\ell),\qquad \boldsymbol{\epsilon}_t\sim\mathcal{N}(\mathbf{0},s^2\mathbf{I}),\ \boldsymbol{\epsilon}_t\in\mathbb{R}^{H\times D},
\label{eq:flow}
\end{equation}
where $\Phi_\theta$ denotes this integration, $H$ the number of actions in a chunk, $D$ their dimension and $s$ the scale of the sampling noise; the first actions of the chunk are executed before the next replan~\cite{black2024pi0,intelligence2025pi05}.
Because $\Phi_\theta$ is a deterministic integration, information placed in $\boldsymbol{\epsilon}_t$ survives into $\mathbf{A}_t$ while the flow pulls the result toward actions the policy has learned~\cite{kao2026flowcontrol}.
Flow Control uses this to steer with a unit direction $\mathbf{u}$ in the world frame: for the first $L$ actions of the chunk, indexed by $h$, it overwrites the translation part of the noise with $\sigma\mathbf{u}$, where $\sigma$ sets the strength of the write, and zeroes the rotation part,
\begin{equation}
\mathrm{FC}(\boldsymbol{\epsilon},\mathbf{u})_{h,1:3}=\sigma\mathbf{u},\qquad \mathrm{FC}(\boldsymbol{\epsilon},\mathbf{u})_{h,4:6}=\mathbf{0}\qquad (h\le L),
\label{eq:fc}
\end{equation}
and keeps all other entries, including the gripper dimension and the later actions, as sampled.

\subsection{Recording interventions}
\label{sec:record}
To replay a correction where it applies, MIKU stores it with a latent key that describes the state in which it was given.
The operator watches a third-person and a wrist view and, at a replan of their choice, presses keys that select $\mathbf{d}\in\{-1,0,1\}^3$ along the world axes; the policy then runs one query with $\mathrm{FC}(\boldsymbol{\epsilon}_t,\mathbf{u})$, $\mathbf{u}=\mathbf{d}/\|\mathbf{d}\|$, and otherwise samples on its own.
For every steered replan, MIKU stores the pair $(\mathbf{k}_t,\mathbf{u})$ in the memory $\mathcal{M}$; it also keeps the keys of the replans at which the policy acted alone, which enter $\boldsymbol{\mu}$ and $\tau$ below but are never replayed.
The key is read from the backbone: the hidden states $\mathbf{h}_t$ of the image tokens at layer 8 of its language model, average-pooled to a $4\times4$ grid per camera, flattened by $\operatorname{vec}(\cdot)$, centered and normalized,
\begin{equation}
\mathbf{k}_t=\frac{\operatorname{vec}(\mathbf{h}_t)-\boldsymbol{\mu}}{\|\operatorname{vec}(\mathbf{h}_t)-\boldsymbol{\mu}\|},
\label{eq:key}
\end{equation}
where $\boldsymbol{\mu}$ is the mean of $\operatorname{vec}(\mathbf{h}_t)$ over all replans of the corrected episodes in the memory, so the key needs no data beyond those episodes.
Among four candidate keys from the policy, layer 8 gave the highest success in a preliminary comparison, and an off-the-shelf image encoder never trained on robot data did as well (Sec.~\ref{sec:keys}).

\subsection{Recall}
\label{sec:recall}
A stored direction should act only at states close to one where it was given.
At every replan of a new episode, MIKU therefore finds the nearest stored key, $j^\star=\arg\max_j\mathbf{k}_t^{\top}\mathbf{k}_j$ over the entries $(\mathbf{k}_j,\mathbf{u}_j)\in\mathcal{M}$, and replays its direction if it is close enough,
\begin{equation}
\boldsymbol{\epsilon}_t\leftarrow
\begin{cases}
\mathrm{FC}(\boldsymbol{\epsilon}_t,\mathbf{u}_{j^\star}) & \text{if } 1-\mathbf{k}_t^{\top}\mathbf{k}_{j^\star}\le\tau,\\
\boldsymbol{\epsilon}_t & \text{otherwise.}
\end{cases}
\label{eq:recall}
\end{equation}
How close is close enough comes from the memory itself.
With $\mathcal{K}$ the keys of all replans in the corrected episodes, steered or not,
\begin{equation}
\tau=\max_{\mathbf{k}\in\mathcal{K}}\ \min_{\mathbf{k}'\in\mathcal{K}\setminus\{\mathbf{k}\}}\bigl(1-\mathbf{k}^{\top}\mathbf{k}'\bigr),
\label{eq:tau}
\end{equation}
the largest distance from a key in $\mathcal{K}$ to its nearest neighbor in $\mathcal{K}$.
The corrected episodes sample the key space at a spacing of at most $\tau$, so a state farther than $\tau$ from every memory entry lies outside what the memory has seen and is left to the policy.
$\tau$ is recomputed from the corrected episodes after each one, so the radius needs no tuning.

Equation~\eqref{eq:recall} has a property that we use to test the hypotheses.
With the sampling noise seeded identically, a rollout with MIKU coincides with the rollout of $\pi_\theta$ until its first recall, so an episode without any recall has exactly the outcome of $\pi_\theta$.
Writing $S_{\textsc{miku}}$ and $S_{\pi_\theta}$ for the success rates, $C$ for the fraction of episodes with at least one recall and $G$ for the mean change in success within those episodes, the gain of MIKU over $\pi_\theta$ is
\begin{equation}
S_{\textsc{miku}}-S_{\pi_\theta}=C\cdot G,
\label{eq:cg}
\end{equation}
an identity rather than a model, which separates how often the memory acts (auxiliary hypothesis ii) from what it does when it acts (i).

\subsection{Consolidation by fine-tuning}
\label{sec:consolidate}
The same corrected episodes can later be distilled into the policy.
Following Flow Control~\cite{kao2026flowcontrol}, we fine-tune $\pi_\theta$ with low-rank adaptation~\cite{hu2021lora} by behavior cloning on the executed actions of the task's own corrected episodes, and denote the result FT.
A single corrected episode holds only about a hundred frames, on which FT quickly overfits, so FT is stopped early: each corrected episode is split into ten consecutive blocks, two are held out, the step with the lowest loss on them is selected, and the model is retrained on all frames for that number of steps.
FT\,+\,MIKU uses the same memory on top of the fine-tuned policy.

\section{Experiments}
\label{sec:exp}

\begin{figure}[t]
\centering
\includegraphics[width=\linewidth]{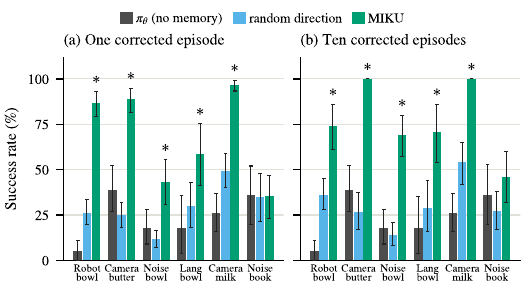}
\caption{\textbf{The gain comes from the recalled direction, not from writing into the noise.}
Success without memory, with a uniformly random direction written at the recalls of MIKU, and with MIKU; (a) one corrected episode (mean over three orders), (b) ten. Error bars: 95\% confidence intervals from a bootstrap over initial states; $*$: MIKU above the random direction on that task ($p<0.05$, sign test over initial states).}
\label{fig:ablation}
\end{figure}

\begin{figure*}[t]
\centering
\includegraphics[width=\linewidth]{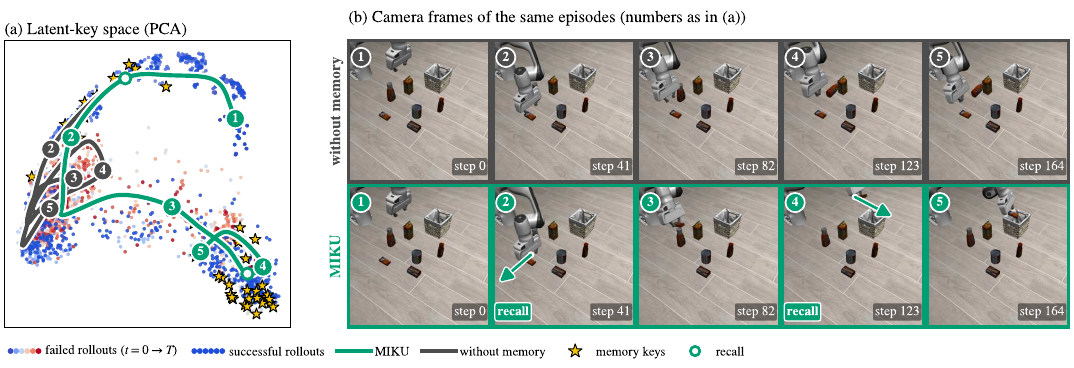}
\caption{\textbf{Recalled corrections turn a failing episode into a success.}
Camera-butter, one held-out state, without memory and with MIKU ($n{=}10$), same start and noise; shown is the MIKU success with the smoothest key trajectory among those recalling only after the start.
(a) PCA of the latent key with no-memory rollouts of other states (failed: blue to red in time; successful: blue); stars: memory keys, rings: recalls (four replans in two pairs), numbers: frames in (b).
(b) Evenly spaced frames; tags mark recalled chunks and arrows the image direction of their $\mathbf{u}$.}
\label{fig:qual}
\end{figure*}

We test the hypotheses of Sec.~\ref{sec:intro} on six perturbed manipulation tasks with interventions from one operator.

\subsection{Setup}
\label{sec:setup}
\textbf{Tasks.}
LIBERO-plus perturbs the LIBERO tasks in seven ways~\cite{fei2025liberoplus,liu2023libero}.
We use six tasks on which our policy succeeds in 5 to 39\% of trials and name each by its perturbation and target object.
In Robot-bowl and Noise-bowl the robot places a black bowl on a plate (LIBERO-Spatial) after a change of its initial joint configuration or under image noise; in Camera-butter and Camera-milk it places the butter or the milk in a basket (LIBERO-Object) seen from a moved camera; in Noise-book it places a book in the back compartment of a caddy (LIBERO-10) under image noise; and in Lang-bowl it moves the black bowl from the stove to the plate given a paraphrase of its instruction\ifsubmission\else\ (App.~\ref{app:tasks})\fi.
Episodes end at success or after 280 steps (520 for Noise-book).

\textbf{Policy.}
$\pi_\theta$ is an openly released $\pi_{0.5}$~\cite{intelligence2025pi05} LIBERO policy, a low-rank adapter trained on an open set of 5,225 successful LIBERO rollouts\ifsubmission\else\footnote{\url{https://huggingface.co/Azuma413/pi05-libero-selfrollout-lora}, \url{https://huggingface.co/datasets/Azuma413/libero-pi05-success-rollouts}}\fi, and is kept frozen.
It replans every 10 steps from chunks of $H{=}50$ actions, and we scale its sampling noise by $s{=}0.1$ in all conditions.
Flow Control uses $\sigma{=}1.5$ and $L{=}10$ for both recording and recall.

\textbf{Interventions.}
The operator corrected 10 episodes per task, each from a different initial state on which $\pi_\theta$ failed and each ending in success, and gave a median of 3 directions per episode, which yields 18 to 39 memory entries per task.
These episodes are the only task data that MIKU uses, and their initial states are disjoint from the evaluation states.

\textbf{Protocol.}
Each condition is evaluated on 20 held-out initial states with 5 rollouts each (21 states for Camera-butter).
For $n\in\{1,3,5\}$ we average over three random orders of the 10 episodes, taking the first $n$; $n{=}10$ uses all of them.
FT trains from the policy's adapter with batch size 32 on the task's own episodes only and stops as described in Sec.~\ref{sec:consolidate}. Because the held-out loss need not track closed-loop success, we also report FT with a fixed 5,000 steps, FT (5k).
We compare conditions with a two-sided sign test over the initial states of each task and with a sign test pooled over all 121 initial states.

\textbf{Retrieve-then-Steer.}
Retrieve-then-Steer~\cite{zhao2026rts} uses the same ten corrected episodes as its memory, with its published similarity thresholds or with thresholds rescaled to the memory (Sec.~\ref{sec:rts})\ifsubmission\else\ (App.~\ref{app:rts})\fi.

\begin{table}[t]
\centering
\caption{Success rate (\%) with ten corrected episodes}
\label{tab:main}
\setlength{\tabcolsep}{2.8pt}
\footnotesize
\begin{tabular}{lccccccc}
\toprule
Method & Robot & Camera & Noise & Lang & Camera & Noise & Mean \\
($n{=}10$) & bowl & butter & bowl & bowl & milk & book & \\
\midrule
$\pi_\theta$ (no memory) & 5 & 39 & 18 & 18 & 26 & 36 & 24 \\
\midrule
RtS, published & 5 & 39 & 18 & 18 & 26 & 36 & 24 \\
RtS, rescaled & 15 & 46 & 32 & 29 & 33 & 35 & 32 \\
\midrule
FT & 92 & 85 & 68 & 60 & 96 & 42 & 74 \\
FT (5k) & \textbf{98} & 83 & \textbf{78} & \textbf{82} & 98 & \textbf{66} & \textbf{84} \\
\midrule
\textbf{MIKU} & 74 & \textbf{100} & 69 & 71 & \textbf{100} & 46 & 77 \\
FT + MIKU & 25 & \textbf{100} & 77 & 79 & 98 & 48 & 71 \\
\bottomrule
\end{tabular}

\par\smallskip
\parbox{\linewidth}{\scriptsize Held-out initial states of each task, 5 rollouts each; best per column in bold. RtS: Retrieve-then-Steer with published or memory-rescaled thresholds (Sec.~\ref{sec:rts}). FT: fine-tuning with early stopping; FT (5k): with a fixed 5,000 steps; FT\,+\,MIKU: recall on top of FT. Fig.~\ref{fig:overview}c varies $n$.}
\end{table}

\subsection{Research hypothesis: replayed corrections improve the policy}
\label{sec:h1}
Replaying the corrections of a single episode raises the six-task mean of $\pi_\theta$ from 24 to 68\% (Fig.~\ref{fig:overview}c), with MIKU and $\pi_\theta$ compared on the same held-out initial states and sampling noise.
The gain is significant on five tasks ($p<0.001$ on each), and on Noise-book success stays at the level of $\pi_\theta$ (35 vs.\ 36\%).
Pooled over all 121 initial states, of the 103 states whose success changes, 96 improve ($p<10^{-20}$).
With the same single episode, MIKU exceeds FT (58\%; 69 of the 88 states that differ favor MIKU, $p<10^{-7}$) and matches FT (5k) (66\%; 47 states favor MIKU and 38 FT (5k), $p=0.39$).
It also matches FT on five episodes (65\%; 49 states favor MIKU and 38 FT, $p=0.28$).
With ten episodes, MIKU matches FT (77 vs.\ 74\%) and FT (5k) is higher (84\%; Tab.~\ref{tab:main}).
Among the 18 single-episode cases (six tasks, three orders), FT falls below $\pi_\theta$ in 3 (4 with 5,000 steps) and MIKU in 1; with three or more episodes, MIKU never does.
In Fig.~\ref{fig:qual}, $\pi_\theta$ alone fails to grasp the butter, whereas MIKU, recalling at four replans, grasps it and places it in the basket.

\subsection{Auxiliary hypothesis (i): the recalled direction matters}
\label{sec:h2}
Two controls keep the recall rule of MIKU and change only the written direction: a uniformly random direction, or the direction of an entry drawn at random from the same memory (random entry; only at $n{=}10$, as a single-episode memory holds one to six entries).
A random direction raises success from 24 to only 29\% with one corrected episode and 31\% with ten, vs.\ 68 and 77\% for MIKU (Fig.~\ref{fig:ablation}), so writing into the noise at the moments of recall does not by itself explain the gain.
Corrections cluster in similar situations, so a random entry often points close to the recalled one (within $45^\circ$ in a third of the recalls), which biases this control toward MIKU; still, MIKU exceeds it on all six tasks (77 vs.\ 63\%), and 57 of the 71 initial states on which the two differ favor MIKU ($p<10^{-6}$).
On Noise-book, whose corrections point in many directions, the random entry falls below $\pi_\theta$ (15 vs.\ 36\%).

\subsection{Auxiliary hypothesis (ii): where fine-tuning outperforms MIKU}
\label{sec:h3}
We group the 1,210 pairs of memory and held-out initial state (per task, three orders for each $n<10$ and one for $n{=}10$) by the share of their rollouts that contain a recall; on pairs without any recall, MIKU acts exactly as $\pi_\theta$ (Eq.~\eqref{eq:cg}), and the hypothesis predicts that FT outperforms MIKU only there.
The memory recalls at nearly every held-out state: from $n{=}3$ on, at least 96\% of the episodes contain a recall on five tasks (80 to 91\% on Noise-book), and only 27 pairs have no recall in any rollout.
On those 27 pairs, both FT variants are 4 to 5 points ahead; on the 1,106 pairs with a recall in every rollout, MIKU is 14 points ahead of FT and level with FT (5k).
Across $n$ (Fig.~\ref{fig:overview}c), MIKU stays level with FT (5k) and exceeds FT up to $n{=}5$ (at $n{=}5$: MIKU 81\%, FT (5k) 82\%, FT 65\%; $p<10^{-3}$ vs.\ FT at each $n$, pooled).
At $n{=}10$, the advantage of FT (5k) (Tab.~\ref{tab:main}) lies on states where the memory recalls, so the hypothesis does not hold there.

\subsection{Comparison with Retrieve-then-Steer}
\label{sec:rts}
Retrieve-then-Steer admits a retrieved chunk only above a cosine similarity of 0.9992, set for memories of thousands of the robot's own rollouts; with ten corrected episodes, the most similar frames of two different episodes reach only 0.957 to 0.993, depending on the task, so it never retrieves (Tab.~\ref{tab:main}).
With the threshold lowered to the 80th percentile of these similarities, Retrieve-then-Steer reaches 32\% on average and is significantly above $\pi_\theta$ only when pooled ($p=0.04$), on no single task, whereas MIKU with the same episodes exceeds it on all six tasks ($p\le0.004$ on five).

\subsection{Choice of the recall key}
\label{sec:keys}
With only the key changed at $n{=}10$, each key centered and given its own radius by Eq.~\eqref{eq:tau}, MIKU succeeds about as often with layer 8 (77\%) as with the SigLIP image features inside $\pi_{0.5}$ (75\%) or with an off-the-shelf SigLIP encoder~\cite{zhai2023siglip} that has never been trained on robot data (80\%); compared with layer 8, these two keys succeed more often on 20 and 30 initial states and less often on 23 and 19 ($p=0.76$ and $0.15$).
States that need the same correction are thus also close in general image features; we read the key from the policy because the policy computes it at every replan anyway.
With the last language-model layer or with the hidden state of the action expert before its velocity projection, which the failure detector SAFE~\cite{gu2025safe} uses as input, it succeeds less often on five of the six tasks (52 and 55\%; $p<10^{-9}$ for each, pooled) and recalls at about twice as many replans (55 and 69\% vs.\ 31\%).

\section{Limitations and Stage 2 Plan}
\label{sec:limits}

\textbf{Which latent space works as a key.}
Keys from the last language-model layer and from the action expert recall about twice as often as layer 8 and succeed less often (Sec.~\ref{sec:keys}), but this comparison cannot tell whether such a key picks the wrong entry or recalls at the wrong states.
Stage 2 separates the two by letting one key decide when to recall and another which entry to replay.

\textbf{The recall rule.}
The radius is set by the most isolated stored key, so one unusual replan widens recall for a whole memory (a single-episode memory fell below $\pi_\theta$ this way).
Separately, success does not grow monotonically with the memory: it fell from five to ten episodes on three tasks, on states where the memory recalls.
Stage 2 compares rules computed from the memory alone (a quantile instead of the maximum, per-entry radii, a vote among the entries within the radius) on all tasks and memory sizes, and reports every rule tried.

\textbf{Other policies and simulators.}
All results come from one flow-matching VLA on one benchmark.
Stage 2 repeats the tests of the research hypothesis and of auxiliary hypothesis (i) with SmolVLA~\cite{shukor2025smolvla}, whose action expert is also trained by flow matching, on LIBERO-plus and on RoboTwin 2.0~\cite{chen2025robotwin2}, whose domain randomization perturbs scenes in other ways.

\textbf{Real robot.}
MIKU uses only quantities a real robot has (the policy's features, the operator's key presses and the corrected episodes), but we have tested it only in simulation.
Stage 2 runs $\pi_{0.5}$ on a UR5e arm in three pick-and-place tasks with a camera or start-pose perturbation under which it succeeds in 10 to 40\% of trials; ten episodes per task are corrected, and MIKU, FT and $\pi_\theta$ are evaluated on 10 held-out initial states with 3 rollouts each.

\textbf{Recall after consolidation.}
FT\,+\,MIKU exceeds FT on five tasks but falls to 25\% on Robot-bowl (FT 92\%).
There, at its first replans, every episode recalls corrections that FT has already partly learned: at the first replan, FT without recall already moves 0.36 along the recalled direction (actions in $[-1,1]$), whereas $\pi_\theta$ moves 0.00.
Replaying them on top derails FT during these replans, not afterwards: restarted from the states that MIKU reaches after these recalls, FT alone succeeds in 63\% ($\pi_\theta$ 71\%), compared with 25\% for FT\,+\,MIKU\ifsubmission\else\ (App.~\ref{app:ftmiku})\fi.
Stage 2 therefore compares two options after fine-tuning: clearing the memory or re-recording its entries with the fine-tuned policy.

\section{Conclusion}
\label{sec:conclusion}

With MIKU on a frozen $\pi_{0.5}$, we tested whether a human correction remains valid at states similar to the one where it was given.
The research hypothesis is supported: replaying the corrections of a single episode raises the six-task mean success from 24 to 68\% without a gradient step, as high as fine-tuning with 5,000 steps on that episode, and no memory of three or more episodes falls below $\pi_\theta$.
Auxiliary hypothesis (i) is supported: with the same recall rule, a random direction raises success only slightly above that of $\pi_\theta$ (29 and 31 vs.\ 24\%), whereas MIKU reaches 68 and 77\% with one and ten episodes and also exceeds a random memory entry on all six tasks.
Auxiliary hypothesis (ii) is rejected at ten episodes: the advantage of fine-tuning with 5,000 steps lies on states where the memory recalls.
A human correction is thus usable from the moment it is given: after one corrected episode, a frozen VLA succeeds on new initial states as often as one fine-tuned for 5,000 steps, and fine-tuning can follow later to consolidate the corrections into the weights.

\clearpage
\bibliographystyle{plainnat}
\bibliography{refs}

@article{black2024pi0,
  title = {{\href{https://arxiv.org/abs/2410.24164}{$\pi_0$: A Vision-Language-Action Flow Model for General Robot Control}}},
  author = {Kevin Black and Noah Brown and Danny Driess and others},
  journal = {arXiv:2410.24164},
  year = {2024}
}

@article{intelligence2025pi05,
  title = {{\href{https://arxiv.org/abs/2504.16054}{$\pi_{0.5}$: a Vision-Language-Action Model with Open-World Generalization}}},
  author = {{Physical Intelligence} and Kevin Black and Noah Brown and others},
  journal = {arXiv:2504.16054},
  year = {2025}
}

@article{kim2024openvla,
  title = {{\href{https://arxiv.org/abs/2406.09246}{OpenVLA: An Open-Source Vision-Language-Action Model}}},
  author = {Moo Jin Kim and Karl Pertsch and Siddharth Karamcheti and others},
  journal = {arXiv:2406.09246},
  year = {2024}
}

@article{brohan2023rt2,
  title = {{\href{https://arxiv.org/abs/2307.15818}{RT-2: Vision-Language-Action Models Transfer Web Knowledge to Robotic Control}}},
  author = {Anthony Brohan and Noah Brown and Justice Carbajal and others},
  journal = {arXiv:2307.15818},
  year = {2023}
}

@article{lipman2022flow,
  title = {{\href{https://arxiv.org/abs/2210.02747}{Flow Matching for Generative Modeling}}},
  author = {Yaron Lipman and Ricky T. Q. Chen and Heli Ben-Hamu and others},
  journal = {arXiv:2210.02747},
  year = {2022}
}

@article{liu2023libero,
  title = {{\href{https://arxiv.org/abs/2306.03310}{LIBERO: Benchmarking Knowledge Transfer for Lifelong Robot Learning}}},
  author = {Bo Liu and Yifeng Zhu and Chongkai Gao and others},
  journal = {arXiv:2306.03310},
  year = {2023}
}

@article{fei2025liberoplus,
  title = {{\href{https://arxiv.org/abs/2510.13626}{LIBERO-Plus: In-depth Robustness Analysis of Vision-Language-Action Models}}},
  author = {Senyu Fei and Siyin Wang and Junhao Shi and others},
  journal = {arXiv:2510.13626},
  year = {2025}
}

@article{wagenmaker2025dsrl,
  title = {{\href{https://arxiv.org/abs/2506.15799}{Steering Your Diffusion Policy with Latent Space Reinforcement Learning}}},
  author = {Andrew Wagenmaker and Mitsuhiko Nakamoto and Yunchu Zhang and others},
  journal = {arXiv:2506.15799},
  year = {2025}
}

@article{wang2024itps,
  title = {{\href{https://arxiv.org/abs/2411.16627}{Inference-Time Policy Steering through Human Interactions}}},
  author = {Yanwei Wang and Lirui Wang and Yilun Du and others},
  journal = {arXiv:2411.16627},
  year = {2024}
}

@article{pari2021vinn,
  title = {{\href{https://arxiv.org/abs/2112.01511}{The Surprising Effectiveness of Representation Learning for Visual Imitation}}},
  author = {Jyothish Pari and Nur Muhammad Shafiullah and Sridhar Pandian Arunachalam and others},
  journal = {arXiv:2112.01511},
  year = {2021}
}

@article{memmel2024strap,
  title = {{\href{https://arxiv.org/abs/2412.15182}{STRAP: Robot Sub-Trajectory Retrieval for Augmented Policy Learning}}},
  author = {Marius Memmel and Jacob Berg and Bingqing Chen and others},
  journal = {arXiv:2412.15182},
  year = {2024}
}

@article{ross2011dagger,
  title = {{\href{https://arxiv.org/abs/1011.0686}{A Reduction of Imitation Learning and Structured Prediction to No-Regret Online Learning}}},
  author = {Stephane Ross and Geoffrey J. Gordon and J. Andrew Bagnell},
  journal = {arXiv:1011.0686},
  year = {2010}
}

@article{kelly2019hgdagger,
  title = {{\href{https://arxiv.org/abs/1810.02890}{HG-DAgger: Interactive Imitation Learning with Human Experts}}},
  author = {Michael Kelly and Chelsea Sidrane and Katherine Driggs-Campbell and others},
  journal = {arXiv:1810.02890},
  year = {2018}
}

@article{liu2022sirius,
  title = {{\href{https://arxiv.org/abs/2211.08416}{Robot Learning on the Job: Human-in-the-Loop Autonomy and Learning During Deployment}}},
  author = {Huihan Liu and Soroush Nasiriany and Lance Zhang and others},
  journal = {arXiv:2211.08416},
  year = {2022}
}

@article{luo2023rlif,
  title = {{\href{https://arxiv.org/abs/2311.12996}{RLIF: Interactive Imitation Learning as Reinforcement Learning}}},
  author = {Jianlan Luo and Perry Dong and Yuexiang Zhai and others},
  journal = {arXiv:2311.12996},
  year = {2023}
}

@article{shi2024yay,
  title = {{\href{https://arxiv.org/abs/2403.12910}{Yell At Your Robot: Improving On-the-Fly from Language Corrections}}},
  author = {Lucy Xiaoyang Shi and Zheyuan Hu and Tony Z. Zhao and others},
  journal = {arXiv:2403.12910},
  year = {2024}
}

@article{belkhale2024rth,
  title = {{\href{https://arxiv.org/abs/2403.01823}{RT-H: Action Hierarchies Using Language}}},
  author = {Suneel Belkhale and Tianli Ding and Ted Xiao and others},
  journal = {arXiv:2403.01823},
  year = {2024}
}

@article{hu2021lora,
  title = {{\href{https://arxiv.org/abs/2106.09685}{LoRA: Low-Rank Adaptation of Large Language Models}}},
  author = {Edward J. Hu and Yelong Shen and Phillip Wallis and others},
  journal = {arXiv:2106.09685},
  year = {2021}
}

@article{gu2025safe,
  title = {{\href{https://arxiv.org/abs/2506.09937}{SAFE: Multitask Failure Detection for Vision-Language-Action Models}}},
  author = {Qiao Gu and Yuanliang Ju and Shengxiang Sun and others},
  journal = {arXiv:2506.09937},
  year = {2025}
}

@article{luo2024hilserl,
  title = {{\href{https://arxiv.org/abs/2410.21845}{Precise and Dexterous Robotic Manipulation via Human-in-the-Loop Reinforcement Learning}}},
  author = {Jianlan Luo and Charles Xu and Jeffrey Wu and others},
  journal = {arXiv:2410.21845},
  year = {2024}
}

@article{tang2026frs,
  title = {{\href{https://arxiv.org/abs/2606.13675}{Improving Robotic Generalist Policies via Flow Reversal Steering}}},
  author = {Andy Tang and William Chen and Andrew Wagenmaker and others},
  journal = {arXiv:2606.13675},
  year = {2026}
}

@article{kao2026flowcontrol,
  title = {{\href{https://arxiv.org/abs/2606.10180}{Flow Control: Steering Vision-Language-Action Models with Simple Real-Time Inputs}}},
  author = {Jonathan C. Kao and Jason Chan and Andy Wang},
  journal = {arXiv:2606.10180},
  year = {2026}
}

@article{zhao2026rts,
  title = {{\href{https://arxiv.org/abs/2605.10094}{Retrieve-then-Steer: Online Success Memory for Test-Time Adaptation of Generative VLAs}}},
  author = {Jianchao Zhao and Huoren Yang and Yusong Hu and others},
  journal = {arXiv:2605.10094},
  year = {2026}
}

@article{wu2026dejavu,
  title = {{\href{https://arxiv.org/abs/2510.10181}{Dejavu: Towards Experience Feedback Learning for Embodied Intelligence}}},
  author = {Shaokai Wu and Yanbiao Ji and Qiuchang Li and others},
  journal = {arXiv:2510.10181},
  year = {2025}
}

@article{murray2026flowdagger,
  title = {{\href{https://arxiv.org/abs/2607.08877}{FlowDAgger: Human-in-the-Loop Adaptation of Generative Robot Policies in Latent Space}}},
  author = {Michael Murray and Daphne Chen and Simran Bagaria and others},
  journal = {arXiv:2607.08877},
  year = {2026}
}

@article{pumacay2024colosseum,
  title = {{\href{https://arxiv.org/abs/2402.08191}{THE COLOSSEUM: A Benchmark for Evaluating Generalization for Robotic Manipulation}}},
  author = {Wilbert Pumacay and Ishika Singh and Jiafei Duan and others},
  journal = {arXiv:2402.08191},
  year = {2024}
}

@article{shukor2025smolvla,
  title = {{\href{https://arxiv.org/abs/2506.01844}{SmolVLA: A Vision-Language-Action Model for Affordable and Efficient Robotics}}},
  author = {Mustafa Shukor and Dana Aubakirova and Francesco Capuano and others},
  journal = {arXiv:2506.01844},
  year = {2025}
}

@article{chen2025robotwin2,
  title = {{\href{https://arxiv.org/abs/2506.18088}{RoboTwin 2.0: A Scalable Data Generator and Benchmark with Strong Domain Randomization for Robust Bimanual Robotic Manipulation}}},
  author = {Tianxing Chen and Zanxin Chen and Baijun Chen and others},
  journal = {arXiv:2506.18088},
  year = {2025}
}

@article{zhou2025liberopro,
  title = {{\href{https://arxiv.org/abs/2510.03827}{LIBERO-PRO: Towards Robust and Fair Evaluation of Vision-Language-Action Models Beyond Memorization}}},
  author = {Xueyang Zhou and Yangming Xu and Guiyao Tie and others},
  journal = {arXiv:2510.03827},
  year = {2025}
}

@article{wang2024vlatest,
  title = {{\href{https://arxiv.org/abs/2409.12894}{VLATest: Testing and Evaluating Vision-Language-Action Models for Robotic Manipulation}}},
  author = {Zhijie Wang and Zhehua Zhou and Jiayang Song and others},
  journal = {arXiv:2409.12894},
  year = {2024}
}

@article{lu2025probing,
  title = {{\href{https://arxiv.org/abs/2502.04558}{Probing a Vision-Language-Action Model for Symbolic States and Integration into a Cognitive Architecture}}},
  author = {Hong Lu and Hengxu Li and Prithviraj Singh Shahani and others},
  journal = {arXiv:2502.04558},
  year = {2025}
}

@article{zhai2023siglip,
  title = {{\href{https://arxiv.org/abs/2303.15343}{Sigmoid Loss for Language Image Pre-Training}}},
  author = {Xiaohua Zhai and Basil Mustafa and Alexander Kolesnikov and others},
  journal = {arXiv:2303.15343},
  year = {2023}
}

@article{mcclelland1995cls,
  title = {Why there are complementary learning systems in the hippocampus and neocortex: Insights from the successes and failures of connectionist models of learning and memory},
  author = {James L. McClelland and Bruce L. McNaughton and Randall C. O'Reilly},
  journal = {Psychological Review},
  volume = {102},
  number = {3},
  pages = {419--457},
  year = {1995}
}

\ifsubmission\else
\clearpage
\appendices

\section{Base policy and implementation details}
\label{app:impl}

\textbf{Base policy.}
$\pi_\theta$ is an openly released rank-16 LoRA adapter (\url{https://huggingface.co/Azuma413/pi05-libero-selfrollout-lora}) on the public $\pi_{0.5}$ LIBERO checkpoint \texttt{lerobot/pi05\_libero\_base}, which pairs a PaliGemma vision-language backbone with a flow-matching action expert~\cite{intelligence2025pi05}.
Its training data are also open (\url{https://huggingface.co/datasets/Azuma413/libero-pi05-success-rollouts}): 5,225 successful episodes (808,143 frames at 10\,Hz) of \texttt{lerobot/pi05\_libero\_base} on the four standard LIBERO suites, selected from 10,000 episodes of which 6,000 had random end-effector drift added to the executed action chunks; 1,359 of the 5,225 successful episodes come from these perturbed episodes.
The adapter was trained for 20,000 steps (batch 32, AdamW, learning rate $10^{-4}$, bfloat16).
The resulting checkpoint is frozen for all experiments.

\textbf{Sampling and Flow Control.}
The action expert integrates 10 Euler steps from noise $\boldsymbol{\epsilon}\in\mathbb{R}^{50\times32}$ (the first 7 dimensions are translation, rotation and gripper; the rest is padding).
We scale the sampling noise by $s{=}0.1$ and execute the first 10 actions of each chunk before replanning.
Flow Control sets the translation dimensions of the first $L{=}10$ chunk steps to $\sigma\mathbf{u}$ with $\sigma{=}1.5$ and their rotation dimensions to zero, and keeps the gripper, the padding and the later steps as sampled.

\textbf{Recall key and radius.}
The key uses the hidden states after layer 8 of the PaliGemma language model at the $2\times256$ image tokens (third-person and wrist camera, $16\times16$ tokens each), average-pooled to a $4\times4$ grid per camera ($32\times2048$ values).
It is centered by the mean over all replans (corrected or not) of the corrected episodes in the memory, L2-normalized and compared by cosine distance; computing it reuses the prefix pass that also produces the action.
The radius $\tau$ is the largest nearest-neighbor cosine distance among the same keys, recomputed for every memory (Tab.~\ref{tab:app-tasks} lists it for the ten-episode memories).
No rollout other than the corrected episodes enters the key, the radius or the evaluation protocol.

\textbf{Fine-tuning (FT).}
FT trains a rank-16 LoRA adapter, initialized from the base adapter, with batch size 32 and seed 1000 on the executed actions of the task's own corrected episodes; observations are regenerated by replaying each episode in simulation and checked against its log.
With a fixed 5,000 steps, FT overfits: with one corrected episode of Noise-bowl or Noise-book (85 and 122 training frames), the flow-matching loss on held-out blocks of the episode is lowest at the first saved checkpoint and, at 5,000 steps, 1.7 to 1.8 times its value before fine-tuning.
Early stopping therefore cuts every corrected episode into ten consecutive blocks, holds out the third and eighth, trains on the rest with a checkpoint every 50 steps (up to 600, 800, 1,000 and 1,500 steps for $n{=}1$, 3, 5 and 10), evaluates the held-out loss with noise and flow times fixed across checkpoints, and retrains on all frames for the step with the lowest loss; no rollout or evaluation state is used.
With one corrected episode, the selected step is 50 for 13 of the 18 models and at most 200 for all of them; with three, five and ten episodes it is 50 to 150, 50 to 300 and 50 to 300. The first two single-episode models (Noise-bowl and Noise-book, first order) were selected with a cap of 1,000 steps, and three five-episode models (Robot-bowl, second and third order; Camera-butter, third order) were trained on an RTX PRO 6000 Blackwell GPU.
FT\,+\,MIKU recalls the memory built from the same episodes on top of the FT model.

\textbf{Hardware and statistics.}
All evaluations of MIKU and of $\pi_\theta$ ran on RTX 6000 Ada GPUs, because the simulator does not render reliably on H200.
Four initial states of task Robot-bowl (25, 26, 29, 31) were first evaluated on an RTX PRO 6000 Blackwell GPU; their base-policy rollouts were repeated on Ada, which changes the base rate of Robot-bowl from 3 to 5\%, and their FT rollouts remain on Blackwell.
Comparisons use a two-sided sign test over initial states on the per-state success counts out of five rollouts.

\section{Tasks and intervention episodes}
\label{app:tasks}

\begin{table}[h]
\centering
\caption{Tasks and memories}
\label{tab:app-tasks}
\setlength{\tabcolsep}{2.4pt}
\scriptsize
\begin{tabular}{lllllrrrrr}
\toprule
Task & ID & Suite & Perturbation & $T_{\max}$ & Base & Eval & $|\mathcal{M}|$ & $\tau$ & Dir./ep. \\
\midrule
Robot-bowl & 281 & Spatial & robot init & 280 & 5 & 20 & 18 & 0.642 & 2 (1--3) \\ 
Camera-butter & 910 & Object & camera & 280 & 39 & 21 & 39 & 0.354 & 4 (3--6) \\ 
Noise-bowl & 1426 & Spatial & sensor noise & 280 & 18 & 20 & 35 & 0.522 & 4 (2--6) \\ 
Lang-bowl & 1265 & Spatial & language & 280 & 18 & 20 & 35 & 0.499 & 4 (2--6) \\ 
Camera-milk & 935 & Object & camera & 280 & 26 & 20 & 20 & 0.407 & 1 (1--8) \\ 
Noise-book & 1734 & 10 & sensor noise & 520 & 36 & 20 & 38 & 0.589 & 3 (2--7) \\ 
\bottomrule
\end{tabular}

\par\smallskip
\parbox{\linewidth}{\scriptsize $T_{\max}$: step limit; Base: success of $\pi_\theta$ (\%); Eval: held-out initial states (5 rollouts each); $|\mathcal{M}|$: entries after ten episodes; $\tau$: recall radius of the ten-episode memory; Dir./ep.: directions per episode, median (range).}
\end{table}

The instructions are 
Robot-bowl: ``pick up the black bowl between the plate and the ramekin and place it on the plate'';
Camera-butter: ``pick up the butter and place it in the basket'';
Noise-bowl: ``pick up the black bowl next to the ramekin and place it on the plate'';
Lang-bowl: ``grasp the darkhued vessel resting on the cooking appliance and set it down on the flat dish'';
Camera-milk: ``pick up the milk and place it in the basket'';
Noise-book: ``pick up the book and place it in the back compartment of the caddy''.

Task Lang-bowl paraphrases the instruction of a LIBERO-Spatial task; Camera-butter and Camera-milk move the camera; Noise-bowl and Noise-book add sensor noise to the images; Robot-bowl changes the robot's initial joint configuration.
In each intervention episode, the operator saw the third-person image with the world axes drawn at the end effector and the wrist image, and each command ran one policy query (10 steps) with Flow Control; at all other replans the policy acted on its own.
Every episode started at step 0 from an initial state on which $\pi_\theta$ had failed, and all episodes succeeded.
Consecutive episodes were 1.08 minutes apart (median of 36 gaps on four tasks), and the ten episodes of a task took 6 to 15 minutes.

\section{Results for every session order}
\label{app:orders}

Tab.~\ref{tab:app-orders} lists the success rate of every memory and fine-tuned model behind Tab.~\ref{tab:main} and Fig.~\ref{fig:overview}c; o$k$ is the $k$-th random order of the ten episodes, and an order's $n{=}3$ and $n{=}5$ subsets contain its $n{=}1$ episode.
A dash marks an evaluation that is still running or not planned (FT\,+\,MIKU at $n{=}3,5$).

\begin{table}[h]
\centering
\caption{Success rate (\%) per session order}
\label{tab:app-orders}
\setlength{\tabcolsep}{2.6pt}
\scriptsize
\begin{tabular}{llrrrrrrrrrr}
\toprule
 & & \multicolumn{3}{c}{$n{=}1$} & \multicolumn{3}{c}{$n{=}3$} & \multicolumn{3}{c}{$n{=}5$} & $n{=}10$ \\
\cmidrule(lr){3-5}\cmidrule(lr){6-8}\cmidrule(lr){9-11}
Method & Task & o0 & o1 & o2 & o0 & o1 & o2 & o0 & o1 & o2 & all \\
\midrule
MIKU & Robot-bowl & 80 & 84 & 97 & 92 & 84 & 95 & 92 & 88 & 97 & 74 \\
 & Camera-butter & 92 & 94 & 80 & 90 & 100 & 95 & 92 & 96 & 96 & 100 \\
 & Noise-bowl & 24 & 45 & 60 & 77 & 78 & 61 & 68 & 80 & 72 & 69 \\
 & Lang-bowl & 54 & 59 & 63 & 66 & 74 & 60 & 75 & 72 & 71 & 71 \\
 & Camera-milk & 98 & 94 & 98 & 99 & 100 & 97 & 100 & 99 & 99 & 100 \\
 & Noise-book & 41 & 24 & 41 & 41 & 49 & 67 & 53 & 58 & 55 & 46 \\
\midrule
FT & Robot-bowl & 31 & 93 & 42 & 70 & 62 & 62 & 68 & 65 & 71 & 92 \\
 & Camera-butter & 90 & 79 & 91 & 83 & 79 & 82 & 82 & 86 & 81 & 85 \\
 & Noise-bowl & 34 & 27 & 54 & 69 & 29 & 41 & 77 & 32 & 52 & 68 \\
 & Lang-bowl & 50 & 40 & 45 & 65 & 48 & 49 & 47 & 46 & 43 & 60 \\
 & Camera-milk & 94 & 95 & 91 & 90 & 99 & 98 & 97 & 95 & 89 & 96 \\
 & Noise-book & 29 & 25 & 32 & 34 & 38 & 46 & 45 & 45 & 54 & 42 \\
\midrule
FT+MIKU & Robot-bowl & -- & -- & -- & -- & -- & -- & -- & -- & -- & 25 \\
 & Camera-butter & -- & -- & -- & -- & -- & -- & -- & -- & -- & 100 \\
 & Noise-bowl & -- & -- & -- & -- & -- & -- & -- & -- & -- & 77 \\
 & Lang-bowl & -- & -- & -- & -- & -- & -- & -- & -- & -- & 79 \\
 & Camera-milk & -- & -- & -- & -- & -- & -- & -- & -- & -- & 98 \\
 & Noise-book & -- & -- & -- & -- & -- & -- & -- & -- & -- & 48 \\
\bottomrule
\end{tabular}

\end{table}

\section{Exact counterfactual and coverage}
\label{app:coverage}

On Noise-bowl at $n{=}1$, 231 of the 232 MIKU rollouts with a recall produce exactly the keys of the corresponding rollout of $\pi_\theta$ up to and including the first recall and differ from the next replan on; in the remaining pair the simulation diverged before the first recall.
Tab.~\ref{tab:app-coverage} gives the two factors of Eq.~\eqref{eq:cg} for every task and $n$.
Grouped by the share of rollouts in which MIKU recalls, over all tasks and $n$ (1,210 pairs of memory and initial state), FT is ahead of MIKU on the 27 pairs without any recall (by 4.4 points with early stopping and 5.2 with 5,000 steps), MIKU is ahead on the 77 partly covered pairs (4.7 and 1.3 points), and on the 1,106 fully covered pairs MIKU is 13.9 points ahead of FT with early stopping and level with FT (5k) (+0.3).

\begin{table}[h]
\centering
\caption{Coverage and gain within covered episodes}
\label{tab:app-coverage}
\setlength{\tabcolsep}{3pt}
\scriptsize
\begin{tabular}{lrrrrrrrr}
\toprule
 & \multicolumn{2}{c}{$n{=}1$} & \multicolumn{2}{c}{$n{=}3$} & \multicolumn{2}{c}{$n{=}5$} & \multicolumn{2}{c}{$n{=}10$} \\
\cmidrule(lr){2-3}\cmidrule(lr){4-5}\cmidrule(lr){6-7}\cmidrule(lr){8-9}
Task & $C$ & $G$ & $C$ & $G$ & $C$ & $G$ & $C$ & $G$ \\
\midrule
Robot-bowl & 99 & +83 & 100 & +85 & 100 & +87 & 100 & +69 \\
Camera-butter & 100 & +50 & 100 & +56 & 100 & +56 & 100 & +61 \\
Noise-bowl & 77 & +32 & 96 & +56 & 100 & +55 & 100 & +51 \\
Lang-bowl & 95 & +43 & 100 & +49 & 100 & +55 & 100 & +53 \\
Camera-milk & 100 & +71 & 99 & +73 & 100 & +73 & 100 & +74 \\
Noise-book & 66 & -1 & 80 & +20 & 87 & +22 & 91 & +11 \\
\bottomrule
\end{tabular}

\par\smallskip
\parbox{\linewidth}{\scriptsize $C$: episodes with at least one recall (\%); $G$: mean change in success within those episodes (points); pooled over session orders.}
\end{table}

\section{Direction controls}
\label{app:direction}

Every control keeps the recall rule of MIKU, so a recall happens at the same kind of state, and changes only the direction that a recall writes (Tab.~\ref{tab:app-direction}).
The random direction is drawn uniformly on the unit sphere at each recall.
The random entry is the direction of an entry drawn uniformly from the same memory at each recall; because corrections cluster in similar situations, it is often close to the recalled direction (within $45^\circ$ at a third of the recalls at $n{=}10$), and at $n{=}1$, where a memory holds one to six entries (one for Camera-milk), it is not a meaningful control and was not run.
A zero translation, run only at $n{=}10$, barely changes the noise because the sampling noise is already small ($s{=}0.1$), and success equals that of $\pi_\theta$.

\begin{table*}[t]
\centering
\caption{Direction controls}
\label{tab:app-direction}
\setlength{\tabcolsep}{4pt}
\footnotesize
\begin{tabular}{lrrrrrrr}
\toprule
 & & \multicolumn{2}{c}{$n{=}1$} & \multicolumn{4}{c}{$n{=}10$} \\
\cmidrule(lr){3-4}\cmidrule(lr){5-8}
Task & $\pi_\theta$ & Rand.\ dir. & MIKU & Zero & Rand.\ dir. & Rand.\ entry & MIKU \\
\midrule
Robot-bowl & 5 & 26 & 87 & 9 & 36 & 68 & 74 \\
Camera-butter & 39 & 25 & 89 & 42 & 27 & 84 & 100 \\
Noise-bowl & 18 & 12 & 43 & 13 & 14 & 55 & 69 \\
Lang-bowl & 18 & 30 & 59 & 20 & 29 & 60 & 71 \\
Camera-milk & 26 & 49 & 97 & 25 & 54 & 95 & 100 \\
Noise-book & 36 & 35 & 35 & 36 & 27 & 15 & 46 \\
\midrule
Mean & 24 & 29 & 68 & 24 & 31 & 63 & 77 \\
MIKU better/worse & -- & 98/6 ($<10^{-21}$) & -- & 101/6 ($<10^{-22}$) & 101/10 ($<10^{-19}$) & 57/14 ($<10^{-6}$) & -- \\
\bottomrule
\end{tabular}

\par\smallskip
\parbox{\linewidth}{\scriptsize Success (\%) on the held-out states; $n{=}1$: mean over the three session orders. Last row: held-out states on which MIKU succeeds more or less often than the control (success counts summed over orders at $n{=}1$), with the pooled sign-test $p$.}
\end{table*}

\section{Recall on top of fine-tuning}
\label{app:ftmiku}
FT\,+\,MIKU recalls on exactly the keys that $\pi_\theta$ would compute in the same state, because the adapters of $\pi_\theta$ and of FT act only on the action expert (the query and value projections of its attention and its action input and output projections) and leave layer 8 of the backbone unchanged.
FT\,+\,MIKU falls below FT only on Robot-bowl, where every episode of MIKU and of FT\,+\,MIKU recalls corrections at its first three replans, mostly the two entries recorded at the start of two corrected episodes.
At the first replan, where observation and sampling noise coincide in all conditions, the mean translation command along the recalled direction (actions in $[-1,1]$) is 0.00 for $\pi_\theta$, 0.36 for FT, 0.70 for MIKU and 0.77 for FT\,+\,MIKU.
After 40 steps, the gripper of FT\,+\,MIKU lies on average 4.5\,cm from that of MIKU in the same episode, and it never closes in 49\% of the episodes (MIKU and FT: none).
To separate the states reached from the policy that has to recover, we ran MIKU for the first 40 steps, then switched off the recall and either kept $\pi_\theta$ or swapped in the weights of FT; with the same sampling noise, the first 40 steps reproduce MIKU's episode in 98 of 100 episodes.
From these states FT succeeds in 63\% and $\pi_\theta$ in 71\% (8 against 5 states, $p=0.58$), against 25\% for FT\,+\,MIKU, so the loss arises while FT executes corrections recorded with $\pi_\theta$, not when it recovers from the states they lead to.
Fig.~\ref{fig:app-ftmiku} shows one such episode.

\begin{figure*}[t]
\centering
\includegraphics[width=\linewidth]{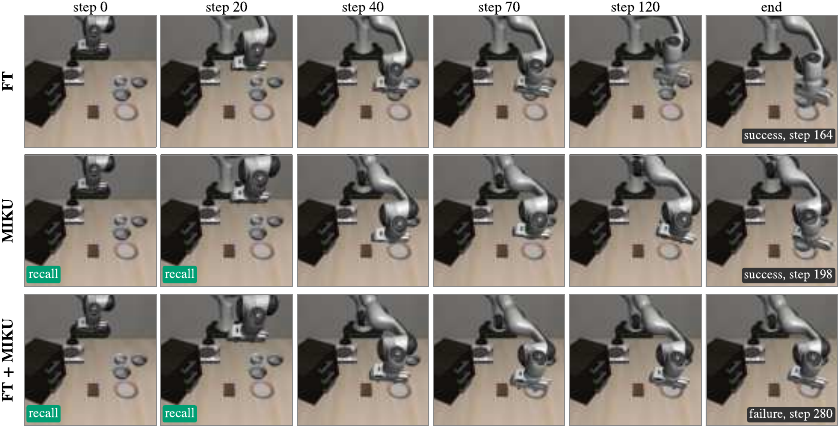}
\caption{\textbf{Replayed corrections derail the fine-tuned policy.}
Robot-bowl, one held-out state, same start and sampling noise in every row; the first state and rollout, in evaluation order, on which FT and MIKU succeed and FT\,+\,MIKU fails. FT alone reaches the bowls by step 40. MIKU and FT\,+\,MIKU recall the same corrections during the first 40 steps (tags mark recalled chunks); MIKU then grasps a bowl and places it, whereas FT\,+\,MIKU stays in place with an open gripper from step 90 until the time limit.}
\label{fig:app-ftmiku}
\end{figure*}

\section{Time to a usable correction}
\label{app:time}
The operator corrected one episode every 1.08 minutes on average, and MIKU's memory is usable as soon as each episode ends.
FT needs a training run after every update: with early stopping, a selection run of up to 600, 800, 1,000 or 1,500 steps for one, three, five or ten episodes plus a final run of the selected 50 to 300 steps; with a fixed schedule, 5,000 steps. We do not compare wall-clock times, because our training runs shared GPUs of different types with other jobs.

\section{Preliminary experiments on the recall rule}
\label{app:rules}

Before fixing the recall rule of Sec.~\ref{sec:recall}, we tried two other rules that also use nothing but the corrected episodes, with the same key.
The first sets the radius to the 0.2-quantile of the distance from the policy-acted replans of the corrected episodes to the nearest corrected key, ignoring corrected keys within two replans of the same episode.
With one episode its radius exceeded 0.68 on every task, and on Noise-bowl it recalled at 71\% of the replans and succeeded in 0 of 50 rollouts, against 5 for $\pi_\theta$ on the same rollouts; we stopped it there.
The second uses no radius: it recalls whenever the nearest stored replan of the corrected episodes is a corrected one, and lets the policy act when it is a replan at which the operator let the policy act.
At $n{=}1$ this rule exceeds $\pi_\theta$ on five tasks and matches it on Noise-book (35.7 against 36.0\%; Tab.~\ref{tab:app-rules}), where it keeps recalling far outside the memory (recall distances 0.66 to 0.80 against at most 0.48 between stored keys); with ten episodes, where three quarters of the stored replans are policy-acted, it recalls less often and reaches 65 and 62\% on Noise-bowl and Lang-bowl and 66\% on Noise-book, where its evaluation was stopped after 93 of the 100 rollouts (final rule: 69, 71 and 46\%).
The final rule, a radius equal to the largest gap between stored keys, was designed after these results.

\begin{table}[h]
\centering
\caption{Recall rules at $n{=}1$}
\label{tab:app-rules}
\setlength{\tabcolsep}{3pt}
\scriptsize
\begin{tabular}{lrrr}
\toprule
Task & $\pi_\theta$ & Nearest replan & Final rule (MIKU) \\
\midrule
Robot-bowl & 5 & 71 & 87 \\
Camera-butter & 39 & 87 & 89 \\
Noise-bowl & 18 & 35 & 43 \\
Lang-bowl & 18 & 51 & 59 \\
Camera-milk & 26 & 87 & 97 \\
Noise-book & 36 & 36 & 35 \\
\bottomrule
\end{tabular}

\par\smallskip
\parbox{\linewidth}{\scriptsize Success (\%), mean of three session orders, of the nearest-replan rule and of the final rule.}
\end{table}

\section{Choice of the recall key}
\label{app:key}
We compared four keys along the policy's processing path with ten corrected episodes, the final recall rule, the same held-out states and rollouts, and everything else as in MIKU (Tab.~\ref{tab:app-keys}): SigLIP patch embeddings of the image tokens before the language model, the hidden states after layer 8 (MIKU's key) and after the last layer (17) of the language model, each average-pooled to the same $4\times4$ grid per camera, and the action expert's hidden state right before its projection to the velocity field at zero noise, averaged over the executed chunk steps, the feature from which SAFE detects failures~\cite{gu2025safe}.
As a fifth key from outside the policy, we used the publicly released SigLIP So400m/14 encoder at 224 pixels~\cite{zhai2023siglip}, which has the architecture of the policy's image encoder but has not been trained on robot data, applied to the same two images and pooled to the same grid.
The action expert's feature was recorded during the corrected episodes; the SigLIP, off-the-shelf SigLIP and last-layer keys of the stored replans were recomputed by replaying the episodes in the simulator, and the layer-8 keys recomputed this way match the recorded ones (cosine similarity at least 0.999).
Both SigLIP keys work as well as layer 8, whereas the last layer and the action expert's feature succeed less often on five of the six tasks (equally often on Camera-butter) and recall at about twice as many replans; on Noise-book the action expert's feature falls far below $\pi_\theta$.
Each key sets its own radius by the same rule, so these results do not separate whether a key fails by choosing the wrong entry or by recalling at the wrong states.

\begin{table}[h]
\centering
\caption{Recall keys at $n{=}10$}
\label{tab:app-keys}
\setlength{\tabcolsep}{2.6pt}
\scriptsize
\begin{tabular}{lrrrrrr}
\toprule
Task & None & Off-the-shelf & SigLIP & Layer 8 & Last layer & Pre-projector \\
\midrule
Robot-bowl & 5 & 97 & 84 & 74 & 58 & 59 \\
Camera-butter & 39 & 96 & 95 & 100 & 100 & 100 \\
Noise-bowl & 18 & 64 & 48 & 69 & 23 & 48 \\
Lang-bowl & 18 & 69 & 69 & 71 & 42 & 65 \\
Camera-milk & 26 & 98 & 99 & 100 & 73 & 55 \\
Noise-book & 36 & 56 & 53 & 46 & 17 & 2 \\
\midrule
Mean & 23.7 & 80.0 & 74.7 & 76.7 & 52.2 & 54.8 \\
Recall (\%) & -- & 36 & 31 & 31 & 55 & 69 \\
vs.\ layer 8 & -- & 30/19 & 20/23 & -- & 6/76 & 12/65 \\
$p$ & -- & 0.15 & 0.76 & -- & $<10^{-15}$ & $<10^{-9}$ \\
\bottomrule
\end{tabular}

\par\smallskip
\parbox{\linewidth}{\scriptsize Success (\%) with the final recall rule and only the key changed. Off-the-shelf: SigLIP encoder not trained on robot data; SigLIP: the image encoder of $\pi_{0.5}$. Recall: share of replans that recall, mean over tasks. vs.\ layer 8: held-out states on which the key succeeds more or less often than layer 8, pooled over the six tasks, and sign-test $p$.}
\end{table}

\section{Retrieve-then-Steer}
\label{app:rts}

We re-implemented Retrieve-then-Steer~\cite{zhao2026rts} on $\pi_\theta$ with the ten corrected episodes of a task as its memory.
Every frame stores its key (the $\pi_{0.5}$ SigLIP patch tokens of both cameras, $2\times2$ average-pooled, concatenated and L2-normalized, computed from the raw simulator images by replaying the episodes) and the next 50 executed actions, with the last action repeated at the end of an episode; all episodes succeed, so no frame is removed by progress calibration.
At every replan we take the 10 most similar frames, keep those above the similarity threshold $\gamma$, remove candidates whose median DTW distance to the others exceeds the upper Tukey fence, average the rest with softmax weights (temperature 0.05; rotations by a weighted mean on $SO(3)$, gripper by weighted vote), and start the Euler integration at $t_0=t_{\min}+(1-t_{\min})\,\mathrm{sigmoid}(-2c)$ from $(1-t_0)\bar{\mathbf{a}}+t_0\boldsymbol{\epsilon}$, with the confidence $c$ of the paper ($s_{\mathrm{ref}}=\gamma$, $s_{\mathrm{scale}}=5\times10^{-4}$, $c_{\max}=50$, $\alpha=1$, $\beta=0.05$).
The paper does not state $t_{\min}$, the DTW cost or the removal rule; we use $t_{\min}=0.5$, Euclidean cost on normalized 7-dimensional actions without a band, and Euler steps of $1/10$ from $t_0$, fixed before any evaluation.
The published threshold $\gamma=0.9992$ is never reached between frames of different corrected episodes (the best similarity of a frame to any frame of another episode is at most 0.957 to 0.993 on the six tasks), so the second variant sets $\gamma$ to the 0.8-quantile of these best similarities, 0.960, 0.976, 0.956, 0.932, 0.986 and 0.944 on Robot-bowl, Camera-butter, Noise-bowl, Lang-bowl, Camera-milk and Noise-book, and $s_{\mathrm{scale}}=0.625\,(1-\gamma)$, which keeps the paper's ratio between the two.
Neither variant adds memory entries during evaluation, as for MIKU at $n{=}10$.

\section{Reproducibility}
\label{app:repro}
Every number and table in this paper is produced by scripts from the stored evaluation outputs (\texttt{paper/rss2027/tools}); the bibliography is generated from the arXiv API.

\fi

\end{document}